\PassOptionsToPackage{table}{xcolor}

\documentclass[10pt,twocolumn,letterpaper]{article}

\usepackage[pagenumbers]{cvpr} %

\definecolor{cvprblue}{rgb}{0.21,0.49,0.74}
\usepackage[pagebackref,breaklinks,colorlinks,allcolors=cvprblue]{hyperref}
\usepackage{pifont}
\usepackage{booktabs}
\usepackage[table]{xcolor}
\usepackage{graphicx}
\usepackage{cuted}
\usepackage{caption}

\def\confName{CVPR}
\def\confYear{2027}
\newcommand{\myparagraph}[1]{\vspace{0pt}\noindent{\bf #1:}}

\title{LatentCycle: Multi-Step Correspondence Guidance\\
for Coherent Video Generation}

\author{
Silpa Vadakkeeveetil Sreelatha$^{1,2}$ \quad
Shravan Nayak$^{3,4}$ \quad
Serge Belongie$^{5}$ \\
Muhammad Awais$^{1,2}$ \quad
Anjan Dutta$^{1,2}$ \\[4pt]
$^{1}$CVSSP, University of Surrey \quad
$^{2}$Surrey Institute for People-Centred AI \\
$^{3}$Mila -- Quebec AI Institute \quad
$^{4}$Universit\'e de Montr\'eal \quad
$^{5}$University of Copenhagen
}

\begin{document}
\maketitle

\begin{strip}
    \centering
    \includegraphics[width=\textwidth]{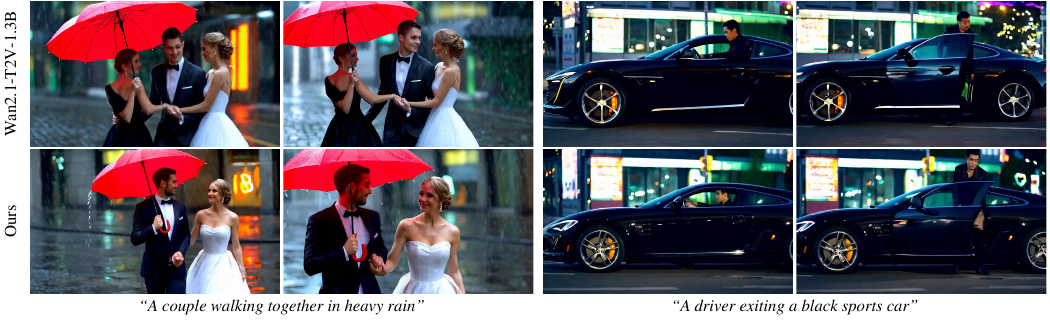}

    \captionsetup{hypcap=false}
    \vspace{-6pt}
   \captionof{figure}{
    \textbf{Qualitative comparison on Wan2.1-T2V-1.3B.}
    Compared with the baseline (top), our guidance (bottom)
    improves prompt adherence (left) and temporal consistency (right),
    preserving the intended number of people and a physically
    plausible car-exiting sequence. All comparisons use
    same prompts, seeds and timestamps.
    }
    \label{fig:teaser}
    \captionsetup{hypcap=true}
\end{strip}

\begin{abstract}
Text-to-video diffusion models achieve impressive visual quality, yet often struggle to maintain coherent motion over time. Recent training-free methods improve temporal quality using motion statistics or temporal attention. In contrast, we explore whether long-range correspondences within the model's own latent representation can provide a direct signal of temporal coherence. We show that predicted-clean latents support meaningful patch correspondences without an external tracker, and that inconsistency over longer temporal cycles becomes increasingly associated with motion smoothness. Building on this observation, we introduce Temporal Cycle Guidance (TCG), a training-free inference-time method that tracks soft latent correspondences through long and skip cycles and minimizes coordinate round-trip error. To mitigate the resulting low-motion shortcut, we introduce partial temporal centering, which attenuates the time-shared component of the guidance update. Experiments on VBench across Wan2.1-T2V-1.3B and CogVideoX-5B demonstrate consistent improvements in temporal coherence and overall video quality, without training, model modification, or an external motion model.
\end{abstract}
    
\section{Introduction}
\label{sec:intro}
\begin{figure*}[t]
    \centering
    \includegraphics[width=\textwidth]{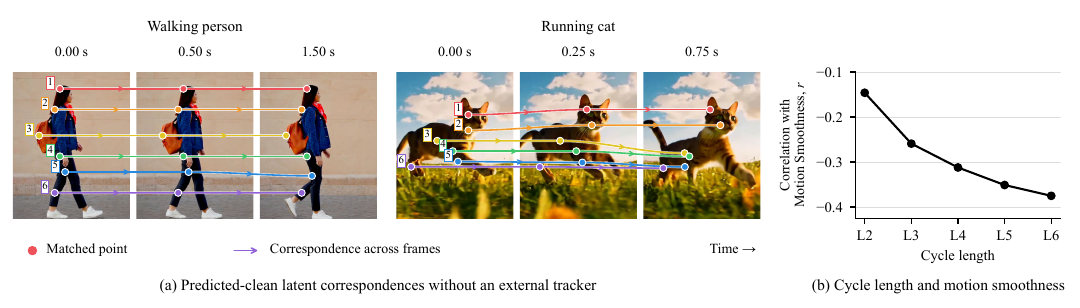}
    \caption{(a) Predicted-clean video latents exhibit meaningful cross-frame correspondences without external tracking models. (b) Longer temporal correspondence cycles show a stronger association with motion smoothness, motivating our Temporal Cycle Guidance (TCG).}
    \label{fig:intro}
\end{figure*}
Video generation has witnessed remarkable advances, producing increasingly realistic videos with strong visual fidelity, text alignment, and complex motion \cite{gao2025seedance10exploringboundaries, he2026videogenerationmodelsworld, wan2025wanopenadvancedlargescale}. Recent diffusion-transformer-based generators such as  CogVideoX \cite{yang2025cogvideox} and Wan2.1 \cite{wan2025wanopenadvancedlargescale} can synthesize high-resolution videos with realistic appearance and diverse dynamics from open-domain text prompts. As spatial generation quality continues to improve, however, temporal coherence remains a persistent limitation \cite{cong2024flatten, Nam_2025_CVPR, NEURIPS2025_771155ab}. Objects may deform across frames, trajectories may drift, and motion may become locally inconsistent despite individual frames remaining visually plausible.

Existing approaches improve temporal consistency through motion-aware training objectives \cite{Lv_2025_ICCV, pmlr-v267-chefer25a}, architectural modifications \cite{Lei_2025_CVPR, ICLR2024_94894cf9}, or auxiliary supervision from optical-flow and tracking models \cite{liang2024movideo, Geng_2025_CVPR, Nam_2025_CVPR, Lei_2025_CVPR, Lee_2025_CVPR}. While effective, these strategies typically require retraining the generator, modifying its architecture, or introducing additional models at inference. More recently, training-free methods have sought to improve temporal coherence directly during diffusion sampling without updating the pretrained generator. VideoGuide leverages guidance from pretrained video diffusion models \cite{Lee_2025_CVPR}, while FlowMo regularizes temporal statistics derived from model predictions \cite{NEURIPS2025_771155ab}, and TeDiO optimizes structural regularities in temporal self-attention \cite{Tursynbek_2026_CVPR}. These methods demonstrate the potential of inference-time temporal regularization using signals available from pretrained generators.

In this work, we investigate a different source of temporal coherence: long-range correspondence consistency in the latent representations of pretrained video diffusion models. Unlike long-range correspondence in conventional point tracking, which typically concerns tracking across extended video sequences, or wide-baseline matching, which involves substantial changes in viewpoint, we use the term to describe correspondence consistency across multiple latent frames within a generated video. Specifically, we consider temporal cycles spanning 2--6 latent frames, allowing us to examine how correspondence errors accumulate across successive frame transitions. We observe that spatial patch descriptors extracted from predicted-clean latents exhibit meaningful correspondences across frames without relying on external tracking networks or intermediate transformer features (Fig.~\ref{fig:intro}). To characterize the temporal consistency of these correspondences, we track spatial locations across multiple frames through temporal cycles of varying lengths and quantify the resulting coordinate round-trip error. Our analysis reveals that longer temporal cycles exhibit a stronger association with motion smoothness than short-range cycles (Fig.~\ref{fig:intro}), suggesting that long-range correspondence consistency captures temporal structure beyond pairwise frame relationships. Building on this observation, we formulate a training-free guidance objective that exploits latent correspondence consistency to improve temporal coherence during diffusion sampling.

Motivated by this observation, we introduce Temporal Cycle Guidance (TCG), a training-free inference-time framework that improves temporal coherence by optimizing multi-step correspondence consistency in the predicted-clean latent space. TCG establishes differentiable correspondences across latent frames and evaluates their consistency by propagating spatial locations through temporal cycles and measuring their coordinate round-trip error. By incorporating correspondence constraints over different temporal horizons, the proposed objective captures both local and long-range temporal relationships. The resulting cycle-consistency loss is backpropagated through the frozen video diffusion model to refine the sampling latent, enabling temporal correction without additional training, architectural modifications, or external motion estimators.

Directly optimizing temporal cycle consistency, however, can favor conservative solutions with reduced motion rather than correcting inconsistent trajectories. Moreover, the resulting latent correction contains both a time-shared component that affects all frames similarly and a frame-dependent component that captures variations in the correction across frames. The time-shared component can introduce global perturbations to the sampling trajectory without specifically addressing temporal inconsistencies. To regulate these effects, we introduce partial temporal centering, which attenuates the time-shared component while retaining the frame-dependent residual. By limiting common-mode perturbations, this mechanism aims to reduce interference with the generator's native motion dynamics while preserving the benefits of correspondence-based guidance.

We evaluate TCG on pretrained text-to-video diffusion models using VBench, comparing its performance against existing training-free approaches. Our method consistently improves temporal coherence while preserving motion dynamics and achieving improvements in perceptual quality, semantic consistency, and overall generation performance. Beyond these gains, TCG is computationally efficient, requiring guidance only during a small number of early denoising steps and reducing inference overhead compared with existing training-free guidance methods. These results demonstrate that TCG provides an effective and efficient approach to improving temporal coherence without compromising the broader generative capabilities of pretrained video diffusion models.

Our main contributions are as follows : \textbf{\ding{172}}  We reveal that pretrained video diffusion latents support temporal correspondences, with long-range cycle consistency providing an intrinsic signal for motion coherence. \textbf{\ding{173}} We propose Temporal Cycle Guidance (TCG), a training-free framework that optimizes multi-step latent correspondence consistency during diffusion sampling. \textbf{\ding{174}} We demonstrate improved temporal coherence and overall generation quality with reduced inference overhead, without additional training or external motion models.

\section{Related Work}
\label{sec:related}

    \myparagraph{Motion Coherence in Video Diffusion Models} Improving motion coherence in video diffusion models has been extensively studied through motion-aware learning objectives, architectural adaptations, and explicit motion supervision. Video LDM \cite{blattmann2023videoldm} introduces temporal layers into pretrained image diffusion models, while AnimateDiff \cite{ICLR2024_94894cf9} learns transferable motion modules to enable temporally consistent video synthesis. VideoJAM \cite{pmlr-v267-chefer25a} jointly models appearance and motion to improve motion generation, whereas Dual-Expert Consistency Model \cite{Lv_2025_ICCV} introduces motion coherence supervision during video diffusion distillation. Other methods incorporate explicit motion representations to constrain video dynamics. MoVideo \cite{liang2024movideo} leverages depth and optical flow for temporally consistent generation, while Motion Prompting \cite{Geng_2025_CVPR} conditions video synthesis on spatially and temporally distributed motion trajectories. AnimateAnything \cite{Lei_2025_CVPR} combines motion-flow conditioning with frequency-domain temporal consistency, and MotionPrompt \cite{Nam_2025_CVPR} employs optical-flow-guided prompt optimization to enhance motion coherence. These methods demonstrate the effectiveness of explicit temporal modeling and motion constraints, but often involve additional training, architectural adaptations, or auxiliary motion representations. In contrast, our approach improves temporal coherence through correspondence-based guidance within the pretrained diffusion model, without modifying its parameters or external motion supervision.

    \myparagraph{Temporal Correspondence in Video Representations}
    TimeCycle~\cite{CVPR2019_CycleTime} introduces temporal cycle consistency as a self-supervised learning objective, using differentiable tracking across video frames to train correspondence representations from unlabeled videos. More recently, DiffTrack~\cite{NEURIPS2025_b2fea79b} investigates emergent correspondence capabilities in pretrained video diffusion transformers, identifying informative query--key attention representations for zero-shot point tracking and correspondence-based generation guidance. Our work differs from TimeCycle in its optimization target: rather than learning correspondence representations, we employ cycle consistency to regularize the sampling trajectory of a frozen video generator. Unlike DiffTrack's attention-based approach, we establish correspondences directly in the predicted-clean latent space and optimize their multi-step coordinate cycle consistency during diffusion sampling.

    \myparagraph{Training-Free Guidance for Coherence} Training-free inference strategies have emerged as an alternative to retraining video diffusion models for improved temporal consistency. FreeInit \cite{wu2023freeinit} refines the spatiotemporal frequency structure of the initial noise, while VideoGuide \cite{Lee_2025_CVPR} incorporates denoised predictions from a guiding video diffusion model into the sampling process. More closely related to our work, FlowMo \cite{NEURIPS2025_771155ab} derives an appearance-debiased temporal representation from model predictions and regularizes its temporal variance to encourage coherent motion. TeDiO \cite{Tursynbek_2026_CVPR} instead exploits structural regularities in temporal self-attention maps to guide sampling. In contrast to these approaches, TCG formulates temporal coherence through multi-step correspondence cycle consistency in the predicted-clean latent space.
\begin{figure*}[t]
    \centering
    \includegraphics[width=\textwidth]{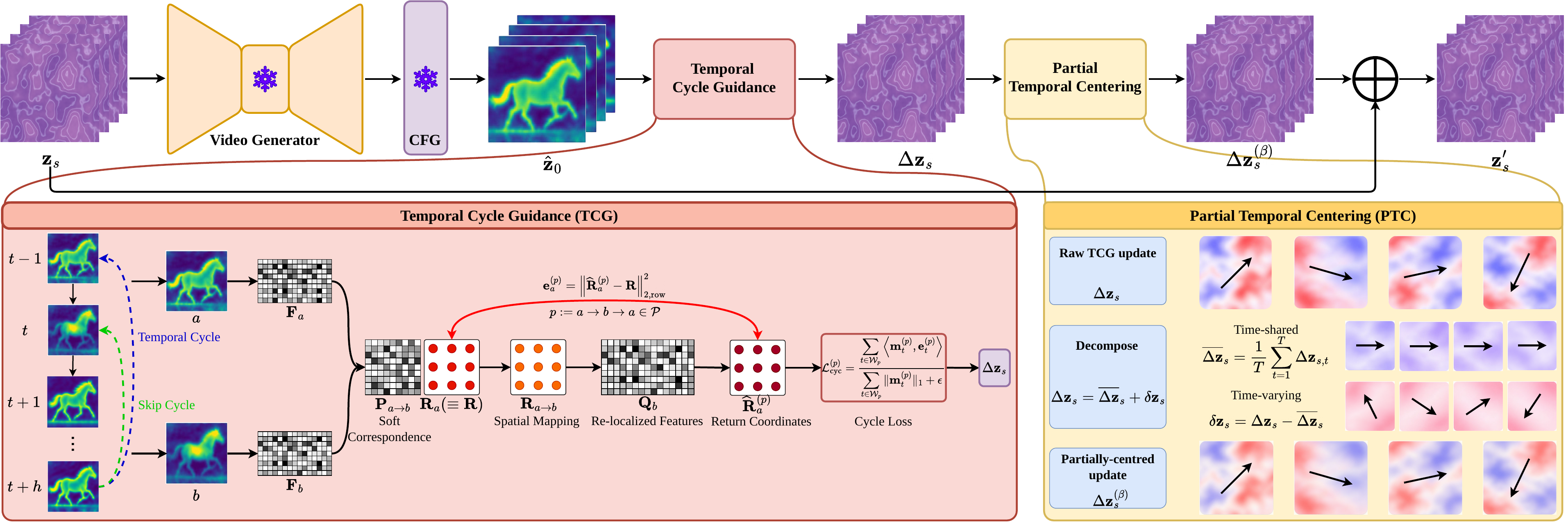}
\caption{\textbf{Temporal Cycle Guidance (TCG) framework.} The upper pipeline shows how TCG and Partial Temporal Centering (PTC) refine the sampling latent of a frozen video diffusion model. The TCG panel (left) illustrates a single cyclic path, where soft correspondences are propagated through feature re-localization. The same procedure extends to long and skip cycles, with return-coordinate errors defining a cycle loss that is backpropagated through the frozen generator. PTC (right) attenuates the time-shared component of the resulting latent update while preserving frame-dependent corrections.}
\label{fig:method}
\end{figure*}

\section{Method}
\label{sec:method}

We introduce \textbf{Temporal Cycle Guidance (TCG)}, a training-free framework for improving temporal coherence during video diffusion sampling. TCG exploits temporal correspondences in the predicted-clean latent representation of a pretrained video diffusion model and enforces their consistency across multiple temporal horizons. The resulting objective guides the sampling trajectory through the frozen generator, while partial temporal centering regulates the induced latent correction to better preserve native motion dynamics. An overview is illustrated in Fig.~\ref{fig:method}.

\subsection{Preliminaries}
\label{sec:preliminaries}

Consider a pretrained video diffusion model parameterized by $\theta$, with noisy video latent $\mathbf{z}_s \in \mathbb{R}^{C \times T \times H \times W}$ at denoising step $s$, where $C$, $T$, $H$, and $W$ denote the latent channels, temporal length, height, and width, respectively. Given a text condition $\mathbf{c}$, we obtain the classifier-free guided velocity prediction $\mathbf{v}_{\theta}^{\mathrm{CFG}}(\mathbf{z}_s,s,\mathbf{c})$. For the flow-matching formulation, the corresponding predicted-clean latent is reconstructed as
\begin{equation}
\hat{\mathbf{z}}_0
=
\mathbf{z}_s
-
\sigma_s \mathbf{v}_{\theta}^{\mathrm{CFG}}
(\mathbf{z}_s,s,\mathbf{c}),
\label{eq:pred_clean}
\end{equation}
where $\sigma_s$ is the noise level associated with the current sampling step. We construct temporal correspondences directly from $\hat{\mathbf{z}}_0$, which provides a differentiable representation of the evolving video without requiring external tracking networks or intermediate transformer features.

\subsection{Latent Temporal Correspondence}
\label{sec:latent_correspondence}

We establish differentiable spatial correspondences across predicted-clean latent frames. Following feature-based tracking and re-localization in self-supervised correspondence learning~\cite{CVPR2019_CycleTime}, we apply these operations directly to the pretrained generator's latent representation, without requiring a separate correspondence encoder.

Given $\hat{\mathbf{z}}_0$, we apply spatial average pooling and extract $\ell_2$-normalized latent features at each spatial location. 
Let $\mathbf{F}_t\in\mathbb{R}^{N\times C}$ denote the normalized features of latent frame $t$, where $N$ is the number of spatial locations. We define a
shared coordinate grid $\mathbf{R}\in\mathbb{R}^{N\times2}$, whose $i$-th row $\mathbf{r}_i$ specifies the spatial position of the corresponding latent feature. For source frame $a$ and target frame $b$, we compute soft correspondences and continuous spatial destinations as
\begin{equation}
\hat{\mathbf{R}}_{a\rightarrow b}
=
\operatorname{softmax}
\left(
\frac{\mathbf{F}_a\mathbf{F}_b^\top}{\tau}
\right)\mathbf{R}.
\end{equation}
Here, $\tau$ controls the sharpness of the correspondence distribution, with softmax applied over target locations. Each row of $\hat{\mathbf{R}}_{a\rightarrow b}$ gives
the estimated destination coordinate in frame $b$ for a latent feature originating from frame $a$.

To illustrate temporal correspondence tracking, we consider a simple cyclic path $p:a\rightarrow b\rightarrow a$. For an initial transition from frame \(a\) to frame \(b\), the estimated coordinates \(\hat{\mathbf R}_{a\rightarrow b}\) generally lie between spatial grid locations. We therefore bilinearly sample the channel features of frame \(b\) at these coordinates and normalize them to obtain the re-localized features:

\[
\mathbf Q_b
=
\operatorname{Norm}\left(
\mathcal B(\mathbf F_b,\hat{\mathbf R}_{a\rightarrow b})
\right).
\]
Here, \(\mathcal B\) denotes bilinear sampling and \(\operatorname{Norm}\) denotes row-wise \(\ell_2\) normalization. 
The re-localized features $\mathbf{Q}_b$, rather than
the original grid features $\mathbf{F}_b$, are
matched against $\mathbf{F}_a$ to estimate the
return coordinates:
\begin{equation}
\hat{\mathbf{R}}_a^{(p)}
=
\operatorname{softmax}
\left(
\frac{\mathbf{Q}_b\mathbf{F}_a^\top}{\tau}
\right)\mathbf{R}.
\end{equation}
The cycle error measures the discrepancy between the estimated return coordinates $\hat{\mathbf{R}}_a^{(p)}$ and the original grid
$\mathbf{R}$. We extend this formulation to multi-step temporal paths in the next section.

\subsection{Multi-Step Temporal Cycle Consistency}
\label{sec:temporal_cycles}

We extend the two-frame cycle introduced in the previous section to multi-step temporal paths by repeatedly applying soft correspondence matching and feature re-localization. Each cyclic path begins and ends at the same frame, allowing us to measure the discrepancy between the original and returned spatial coordinates. Our analysis in Fig.~\ref{fig:intro} indicates that longer temporal cycles exhibit a stronger association with motion smoothness. However, consistency over an extended trajectory does not necessarily imply consistency over its intermediate intervals. We therefore consider cycles of varying lengths to constrain both local and longer-range temporal relationships. Following temporal cycle constructions in correspondence learning~\cite{CVPR2019_CycleTime}, we consider two families of cycles, long and skip, which differ in their intermediate transitions and temporal horizons:
\begin{equation}
\begin{aligned}
\pi_h^{\mathrm{long}}(t):
t \to t+1 \to \cdots \;& \to t+h-1 \\
&\to t+h-2 \to \cdots \to t,\\
\pi_k^{\mathrm{skip}}(t):\;&
t \to t+k \to t.
\end{aligned}
\label{eq:cycle_paths}
\end{equation}
Here, $h$ denotes the number of distinct frames visited by a long cycle, while $k$ denotes the temporal offset of a skip cycle. The notation $\pi_h^{\mathrm{long}}(t)$
and $\pi_k^{\mathrm{skip}}(t)$ specifies the corresponding cycle starting at frame $t$. Long cycles propagate correspondences through consecutive frames before reversing the sequence, whereas skip cycles directly connect temporally separated frames. Both constructions use feature re-localization at every transition.

Let $\mathcal{P}$ denote the set of cycle configurations,
consisting of long cycles $\pi_h^{\mathrm{long}}$
and skip cycles $\pi_k^{\mathrm{skip}}$. For each configuration $p\in\mathcal{P}$, we define $\mathcal{W}_p$ as the set of valid
starting frames. These sets depend on the cycle type and its temporal horizon:

\begin{equation}
\begin{aligned}
\mathcal{W}_{\pi_h^{\mathrm{long}}}
&=\{1,\ldots,T-h+1\},\\
\mathcal{W}_{\pi_k^{\mathrm{skip}}}
&=\{1,\ldots,T-k\}.
\end{aligned}
\end{equation}

Thus, each selected cycle configuration is evaluated over all admissible temporal windows rather than a single starting frame. 
For a configuration $p$ starting at frame $t$,
let $\hat{\mathbf{R}}_t^{(p)}
\in\mathbb{R}^{N\times2}$
denote the estimated coordinates after returning
to the starting frame.

\begin{equation}
\mathbf{e}_t^{(p)}
=
\left\|
\hat{\mathbf{R}}_t^{(p)}
-
\mathbf{R}
\right\|_{2,\mathrm{row}}^2,
\label{eq:cycle_error}
\end{equation}
where the squared Euclidean norm is computed row-wise. The objective measures coordinate return consistency rather
than displacement magnitude; thus, substantial motion can
still yield low cycle error when correspondences remain
consistently trackable.

\myparagraph{Confidence-Aware Cycle Objective}
To reduce the influence of ambiguous correspondences,
we construct a binary validity mask $\mathbf{m}_t^{(p)}\in\{0,1\}^N$,
whose $i$-th entry indicates whether the correspondence originating at location $i$ is retained. For each source location, we compute the maximum cosine similarity with target-frame features at the first transition as its confidence score. We retain locations whose confidence is at least the median score, filtering out low-confidence correspondences. The resulting mask identifies valid correspondences for computing the cycle-consistency objective for path $p$, given by:

\begin{equation}
\mathcal{L}_{\mathrm{cyc}}^{(p)}
=
\frac{
\displaystyle\sum_{t\in\mathcal{W}_p}
\left\langle
\mathbf{m}_t^{(p)},\mathbf{e}_t^{(p)}
\right\rangle
}{
\displaystyle\sum_{t\in\mathcal{W}_p}
\|\mathbf{m}_t^{(p)}\|_1+\epsilon
},
\label{eq:cycle_loss}
\end{equation}
Here, $\langle\cdot,\cdot\rangle$ denotes the inner product,
summing the element-wise products of the validity mask
and cycle errors. $\epsilon$ ensures numerical stability, and the mask is treated as fixed during differentiation.

To incorporate correspondence constraints across different temporal horizons without evaluating all configurations at every denoising step, we adopt stochastic multi-path
guidance. At each guided step $s$, we uniformly sample a configuration $p_s\sim\mathcal{U}(\mathcal{P})$ and evaluate its cycle-consistency loss over all admissible starting frames. This provides a stochastic estimate of the equally weighted multi-path objective while reducing correspondence computation.

\subsection{Training-Free Temporal Cycle Guidance}
\label{sec:cycle_guidance}

We incorporate the multi-step cycle-consistency objective directly into the diffusion sampling process. At each guided denoising step $s$, the selected cycle loss is evaluated on the predicted-clean latent, and its gradient is computed with respect to the current sampling latent:
\begin{equation}
\mathbf{g}_s
=
\nabla_{\mathbf{z}_s}
\mathcal{L}_{\mathrm{cyc}}^{(p_s)}
\left(
\hat{\mathbf{z}}_0(\mathbf{z}_s)
\right).
\label{eq:guidance_gradient}
\end{equation}
The gradient propagates through the predicted-clean reconstruction and the frozen diffusion model, accounting for the dependence of the model prediction on $\mathbf{z}_s$. We then perform a gradient-based optimization step to obtain an intermediate latent $\mathbf{z}_s^{\mathrm{opt}}$, yielding the realized correction $\Delta\mathbf{z}_s=\mathbf{z}_s^{\mathrm{opt}}-\mathbf{z}_s$.

\begin{table*}[!htbp]
\centering
\caption{VBench evaluation on Wan2.1-T2V-1.3B using Wan-expanded prompts and CogVideoX-5B using CogVideoX-specific expanded prompts. Higher is better. Best results within each backbone are highlighted in bold.}
\label{tab:vbench}
\begin{tabular*}{\textwidth}{@{\extracolsep{\fill}}l|cccccc@{}}
\toprule
\textbf{Method}
& \shortstack{Motion\\Smoothness $\uparrow$}
& \shortstack{Dynamic\\Degree $\uparrow$}
& \shortstack{Subject\\Consistency $\uparrow$}
& \shortstack{Quality\\Score $\uparrow$}
& \shortstack{Semantic\\Score $\uparrow$}
& \shortstack{Final\\Score $\uparrow$} \\
\midrule
Wan2.1-T2V-1.3B
& 98.442 & 70.000 & 94.691
& 85.574 & 75.610 & 83.581 \\
+ FlowMo
& 98.201 & 75.556 & 94.038
& 85.335 & 75.549 & 83.378 \\
+ TCG (Ours)
& \textbf{98.512} & \textbf{76.389} & \textbf{94.876}
& \textbf{85.621} & \textbf{75.889}
& \textbf{83.675} \\
\midrule
CogVideoX-5B
& 97.770 & 81.670 & 92.860
& 81.480 & 69.750 & 79.130 \\
+ FlowMo
& \textbf{97.950} & 76.110 & 93.110
& 81.210 & 68.700 & 78.710 \\
+ TCG (Ours)
& 97.940 & \textbf{82.220} & \textbf{93.780}
& \textbf{82.160} & \textbf{71.680}
& \textbf{80.070} \\
\bottomrule
\end{tabular*}
\end{table*}

\myparagraph{Partial Temporal Centering}
Although minimizing cycle inconsistency encourages temporal trackability, direct optimization can also favor reduced correspondence displacement, potentially suppressing the generator's native dynamics. Rather than modifying the correspondence objective, we regulate the temporal structure of the resulting latent correction.

Specifically, we decompose $\Delta\mathbf{z}_s$ into a time-shared component, given by its temporal mean $\overline{\Delta\mathbf{z}}_s=\frac{1}{T}\sum_{t=1}^{T}\Delta\mathbf{z}_{s,t}$, and a frame-dependent residual. We attenuate the time-shared component through partial temporal centering:
\begin{equation}
\Delta\mathbf{z}_s^{(\beta)}
=
\Delta\mathbf{z}_s
-
\beta\overline{\Delta\mathbf{z}}_s,
\label{eq:partial_centering}
\end{equation}
where $\beta\in[0,1]$ controls its attenuation. This preserves the frame-dependent residual while retaining a fraction $(1-\beta)$ of the time-shared component. Importantly, partial centering is applied to the realized optimizer update rather than directly to the raw gradient, ensuring that it regulates the actual correction injected into the sampling trajectory.

The partially centered correction is incorporated into the current latent as
\begin{equation}
\mathbf{z}_s^{\mathrm{TCG}}
=
\mathbf{z}_s
+
\Delta\mathbf{z}_s^{(\beta)}.
\label{eq:final_guided_latent}
\end{equation}
The diffusion sampler subsequently proceeds from $\mathbf{z}_s^{\mathrm{TCG}}$ using its original denoising schedule. We apply TCG only during early denoising steps, allowing correspondence-based corrections to influence subsequent temporal generation while limiting guidance overhead. Throughout the procedure, the pretrained model remains frozen and no external motion estimator or additional training is required.

\section{Experiments}
\label{sec:experiments}
We conduct quantitative and qualitative experiments to evaluate the effectiveness of Temporal Cycle Guidance (TCG) in improving temporal coherence. We investigate whether multi-step correspondence consistency improves motion smoothness without suppressing motion dynamics. We also assess subject consistency, visual quality, and semantic alignment to examine the broader effects of temporal guidance. Finally, we conduct ablation studies to analyze the contributions of partial temporal centering, temporal cycle configurations, and guidance duration.

\subsection{Experimental Setup}
\label{sec:experimental_setup}

\myparagraph{Models and Benchmarks}
We evaluate TCG using two pretrained text-to-video diffusion models: Wan2.1-T2V-1.3B~\cite{wan2025wanopenadvancedlargescale} and CogVideoX-5B~\cite{yang2025cogvideox}. These backbones allow us to examine the applicability of our training-free guidance framework across video-generation architectures. We use VBench~\cite{huang2023vbench} for quantitative evaluation, focusing on Motion Smoothness, Dynamic Degree, and Subject Consistency, alongside measures of visual and semantic quality.

\myparagraph{Baselines}
We compare TCG against the unguided generation of each pretrained backbone and FlowMo~\cite{NEURIPS2025_771155ab}, an inference-time guidance approach that regularizes temporal statistics to influence video motion. We use the official implementation released by the FlowMo authors to reproduce their results under our evaluation settings. These comparisons examine whether explicitly constraining multi-step latent correspondences provides benefits beyond the motion characteristics of the original generator and an existing training-free guidance method.

\myparagraph{Evaluation Protocol}
For VBench, we use Wan-expanded prompts for Wan2.1-T2V-1.3B and CogVideoX-oriented expanded VBench prompts for CogVideoX-5B. We generate five videos per prompt using different random seeds and report Motion Smoothness (MS), Dynamic Degree (DD), Subject Consistency (SC), Quality Score, Semantic Score, and Final Score. All metrics are reported on a 0--100 scale, with higher values indicating better performance. For qualitative comparisons, we use identical prompts, random seeds, and sampled timestamps for each baseline--TCG pair.

\myparagraph{Implementation Details}
For Wan2.1-T2V-1.3B, we generate 81-frame videos at $832\times480$ resolution using 50 UniPC sampling steps, a classifier-free guidance scale of 5.0, and scheduler shift 5.0. For CogVideoX-5B, we generate 81-frame videos at $720\times480$ resolution and 16 FPS using 50 DDIM sampling steps with a classifier-free guidance scale of 6.0. CogVideoX employs velocity prediction, and its inference pipeline is implemented using Diffusers.

For TCG, we perform one fresh Adam update per guided denoising step with learning rate $5\times10^{-3}$, applying guidance during the first five denoising steps. We use spatial average pooling with factor 2 and a correspondence temperature of $\tau=0.005$. At each guided step, we uniformly sample a cycle configuration from long cycles spanning 2--6 frames and skip cycles with temporal offsets of 2--5 frames. Correspondences are filtered based on the median first-transition cosine similarity and spatial validity. Partial temporal centering uses $\beta=0.5$. The pretrained model parameters remain frozen throughout guidance. Additional implementation details are provided in Sec.~\ref{sec:supp_implementation}. A detailed analysis of inference-time computational cost, including runtime comparisons and GPU memory requirements, is provided in Sec.~\ref{sec:supp_computation} of the supplementary material.

\begin{figure*}[!ht]
 \centering
 \includegraphics[width=\textwidth]{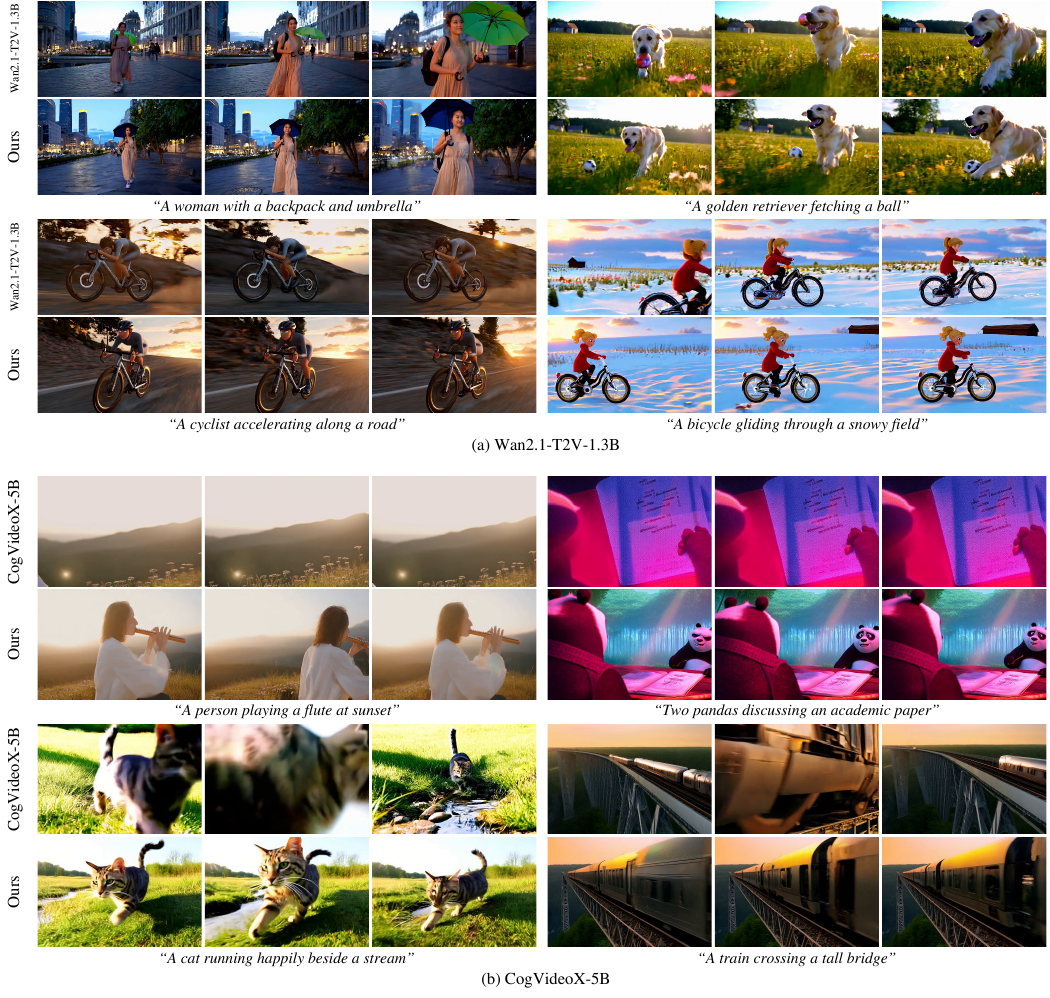}
\caption{\textbf{Qualitative comparisons across two video-generation backbones.} Baseline (top) and TCG-guided (bottom) results are shown for (a) Wan2.1-T2V-1.3B and (b) CogVideoX-5B. The comparisons highlight temporal coherence, motion continuity, and prompt-specific actions, including ball fetching, flute playing, and panda interactions. All pairs use identical prompts, seeds, and sampled timestamps.}
 \label{fig:main_qualitative}
\end{figure*}

\subsection{Results}
\label{sec:quantitative_results}

\myparagraph{Quantitative results} We evaluate whether TCG improves temporal coherence while preserving motion dynamics and overall generation quality. Table~\ref{tab:vbench} compares TCG against unguided generation and FlowMo~\cite{NEURIPS2025_771155ab} on Wan2.1-T2V-1.3B and CogVideoX-5B. We focus on Motion Smoothness and Dynamic Degree to examine whether improvements in temporal coherence are achieved without suppressing motion, while Subject Consistency and aggregate VBench scores assess the broader effects on generation quality. A detailed breakdown of all 16 VBench evaluation dimensions is provided in Sec.~\ref{sec:supp_vbench} of the supplementary material.

Across both backbones, TCG consistently improves Motion Smoothness and Dynamic Degree over unguided generation, suggesting that improved temporal coherence does not come at the expense of reduced motion dynamics. This is particularly important for cycle-consistency guidance, where minimizing correspondence errors may otherwise favor limited motion. TCG also achieves higher Subject Consistency, Quality, Semantic, and Final scores on both models, indicating that the temporal corrections preserve or improve other aspects of video generation. Compared with FlowMo, TCG achieves better performance across all reported metrics on Wan2.1-T2V-1.3B. On CogVideoX-5B, TCG outperforms FlowMo on all metrics except Motion Smoothness, where FlowMo achieves a marginally higher score. Notably, TCG achieves higher Dynamic Degree and Subject Consistency on both backbones, highlighting its ability to balance temporal coherence with motion preservation and visual consistency.

Overall, these results demonstrate that multi-step correspondence guidance improves temporal coherence while maintaining dynamic and visually consistent generation. The consistent gains across two pretrained backbones support the applicability of TCG without additional training.

\myparagraph{Qualitative results} Figure~\ref{fig:main_qualitative} presents qualitative comparisons between TCG and unguided generation on Wan2.1-T2V-1.3B and CogVideoX-5B, using identical prompts, random seeds, and sampled timestamps. Across both backbones, the guided results illustrate more coherent temporal progression of moving subjects and their interactions with the scene. In particular, TCG provides clearer depictions of motion-related actions, such as the dog fetching a ball and the interaction between two pandas. These observations complement the quantitative improvements in Motion Smoothness and Subject Consistency, suggesting that multi-step correspondence guidance helps maintain temporal coherence while preserving meaningful motion. Additional qualitative results are provided in \cref{sec:supp_qualitative_results}.

\subsection{Ablation Studies}
\label{sec:ablations}

We conduct ablation studies on Wan2.1-T2V-1.3B to investigate the effects of temporal centering, cycle families, and guidance duration.

\begin{table}[t]
\centering
\caption{Effect of temporal centering in TCG on Wan2.1-T2V.}
\label{tab:centering_ablation}
\begin{tabular}{l|cc}
\toprule
\textbf{Setting}
& \textbf{MS} $\uparrow$
& \textbf{DD} $\uparrow$ \\
\midrule
TCG ($\beta=0$)
& 98.509 & 72.222 \\
TCG ($\beta=0.5$)
& \textbf{98.512} & \textbf{76.389} \\
\bottomrule
\end{tabular}
\end{table}

\myparagraph{Effect of Partial Temporal Centering}
We investigate the role of partial temporal centering in balancing motion smoothness and dynamics. As demonstrated in Table~\ref{tab:centering_ablation}, direct cycle guidance without centering ($\beta=0$) achieves high Motion Smoothness but lower Dynamic Degree. This suggests that minimizing cycle inconsistency alone may favor reduced correspondence displacement, potentially suppressing motion. Introducing partial temporal centering ($\beta=0.5$) improves Dynamic Degree while maintaining comparable Motion Smoothness.
These results suggest that attenuating the time-shared latent update helps preserve motion dynamics without sacrificing temporal smoothness.

\myparagraph{Effect of Temporal Cycle Families}
We evaluate long and skip cycles separately to understand their contributions to temporal coherence. Long cycles constrain correspondences through successive frame transitions, while skip cycles enforce consistency between temporally separated frames. As shown in Table~\ref{tab:cycle_family_ablation}, long-only guidance maintains higher Dynamic Degree, whereas skip-only guidance achieves slightly higher Motion Smoothness and Subject Consistency. Combining both families achieves the highest Motion Smoothness while maintaining the Dynamic Degree of long-only guidance and Subject Consistency close to skip-only guidance. This suggests that the two cycle families provide complementary constraints across different temporal horizons.

\begin{table}[t]
\centering
\caption{Effect of long, skip, and mixed temporal cycle configurations using TCG on Wan2.1-T2V.}
\label{tab:cycle_family_ablation}
\begin{tabular}{l|ccc}
\toprule
\textbf{Cycle Family}
& \textbf{MS} $\uparrow$
& \textbf{DD} $\uparrow$
& \textbf{SC} $\uparrow$ \\
\midrule
Long only
& 98.410 & \textbf{76.389} & 94.461 \\
Skip only
& 98.430 & 73.611 & \textbf{94.891} \\
Mixed (Ours)
& \textbf{98.512} & \textbf{76.389} & 94.876 \\
\bottomrule
\end{tabular}
\end{table}

\begin{table}[t]
\centering
\caption{Effect of guidance duration using TCG on Wan2.1-T2V.}
\label{tab:guidance_duration}
\begin{tabular}{l|ccc}
\toprule
\textbf{Guided Steps}
& \textbf{MS} $\uparrow$
& \textbf{DD} $\uparrow$
& \textbf{SC} $\uparrow$ \\
\midrule
5
& \textbf{98.512} & 76.389 & \textbf{94.876} \\
7
& 98.215 & 76.389 & 94.571 \\
10
& 97.120 & \textbf{77.778} & 94.564 \\
\bottomrule
\end{tabular}
\end{table}

\myparagraph{Effect of Guidance Duration}
We examine how the duration of guidance affects generation performance using the mixed-cycle configuration with $\beta=0.5$. Table~\ref{tab:guidance_duration} shows that the shortest evaluated guidance duration achieves the highest Motion Smoothness and Subject Consistency. Extending guidance to later denoising steps progressively reduces Motion Smoothness, although Dynamic Degree increases slightly at the longest duration. These observations suggest that applying correspondence guidance during early denoising is sufficient to improve temporal coherence, while additional updates do not necessarily provide further benefits. Restricting guidance to early steps also reduces inference-time optimization overhead.

\section{Conclusion}
\label{sec:conclusion}

We present Temporal Cycle Guidance (TCG), a training-free approach for improving temporal coherence in video diffusion models. TCG constructs multi-step correspondences directly from predicted-clean latent features and enforces consistency through long and skip temporal cycles. To mitigate potential motion suppression during cycle optimization, we introduce partial temporal centering, which attenuates the time-shared component of the latent correction while retaining frame-dependent updates. Experiments on Wan2.1-T2V-1.3B and CogVideoX-5B demonstrate improvements in temporal smoothness, motion dynamics, and subject consistency, alongside gains in overall generation quality. Ablation studies further highlight the complementary roles of temporal cycle configurations and the importance of regulating guidance updates. These findings establish multi-step latent correspondence consistency as an effective training-free guidance signal for temporally coherent video generation.

\section*{Acknowledgements}
This work was supported in part by the Pioneer Centre for AI, DNRF grant number P1. Silpa also thanks the ELLIS PhD Program for support. The authors acknowledge the use of resources provided by the Isambard-AI National AI Research Resource (AIRR) \cite{mcintoshsmith2024isambardaileadershipclasssupercomputer}. Isambard-AI is operated by the University of Bristol and is funded by the UK Government’s Department for Science, Innovation and Technology (DSIT) via UK Research and Innovation; and the Science and Technology Facilities Council [ST/AIRR/I-A-I/1023]. 

\section*{LLM Usage Statement}
ChatGPT was used to assist with drafting, language editing, and improving the clarity and organization of the manuscript, including the Introduction, Method, Experiments, and Conclusion sections. It was also used to assist with mathematical notation, figure presentation, and interpretation of experimental results. The authors reviewed and verified the final manuscript and retained responsibility for the methodology, experiments, and reported findings. Codex also assisted during the implementation phase.
{
    \small
    \bibliographystyle{ieeenat_fullname}
    \bibliography{main}
}

\appendix
\clearpage
\maketitlesupplementary

\setcounter{figure}{0}
\renewcommand{\thefigure}{\Alph{figure}}

\setcounter{table}{0}
\renewcommand{\thetable}{\Alph{table}}

\section{Limitations}
\label{sec:supp_limitations}

Although TCG improves temporal coherence without additional training, several limitations remain. First, the effectiveness of cycle guidance depends on the reliability of correspondences extracted from predicted-clean latent features. Ambiguous visual structures, occlusions, rapid motion, and substantial changes in appearance may lead to inaccurate correspondences. While confidence-based filtering reduces the influence of uncertain matches, it does not eliminate correspondence errors.

TCG requires additional gradient computation during inference, increasing computational and memory requirements compared with unguided sampling. Although restricting guidance to early denoising steps limits runtime overhead, the need to backpropagate through the generator remains a practical consideration for larger video diffusion models.

\section{Additional Implementation Details}
\label{sec:supp_implementation}

\subsection{Backbone Configurations}

We evaluate TCG using Wan2.1-T2V-1.3B and CogVideoX-5B, retaining the native generation configurations of each pretrained backbone. Table~\ref{tab:backbone_settings} summarizes the model-specific settings, including video resolution, frame rate, sampling scheduler, classifier-free guidance scale, and evaluation prompts. Both backbones generate 81-frame videos at 16 FPS using 50 denoising steps, while their spatial resolutions, schedulers, and guidance scales differ.

\begin{table}[h]
\centering
\caption{Backbone-specific generation settings used in our experiments.}
\label{tab:backbone_settings}
\small
\setlength{\tabcolsep}{4pt}
\resizebox{\columnwidth}{!}{%
\begin{tabular}{lcc}
\toprule
\textbf{Setting} &
\textbf{Wan2.1-T2V-1.3B} &
\textbf{CogVideoX-5B} \\
\midrule
Resolution & $832\times480$ & $720\times480$ \\
Frames & 81 & 81 \\
FPS & 16 & 16 \\
Sampling steps & 50 & 50 \\
Scheduler & UniPC & DDIM \\
CFG scale & 5.0 & 6.0 \\
Scheduler shift & 5.0 & -- \\
Prediction type & Flow matching & Velocity prediction \\
VBench prompts & Wan-expanded & CogVideoX-expanded \\
Seeds per prompt & 5 & 5 \\
\bottomrule
\end{tabular}%
}
\end{table}

\subsection{Latent Correspondence Computation}

We construct temporal correspondences directly from the predicted-clean latent representation at each guided denoising step. For Wan2.1-T2V-1.3B, the predicted-clean latent has dimensions $16\times21\times60\times104$, corresponding to latent channels, temporal length, height, and width. We apply spatial average pooling with a factor of two, producing a $30\times52$ spatial feature grid for each latent frame. Each spatial location is represented by a 16-dimensional channel feature vector, which is normalized using its $\ell_2$ norm before correspondence computation.

Soft correspondence probabilities are computed using cosine similarity with temperature $\tau=0.005$, followed by softmax normalization over target-frame locations. The estimated destination of each source location is obtained as the probability-weighted average of target-frame coordinates. Since these estimated coordinates are continuous, we bilinearly sample the target-frame latent features at the corresponding locations and apply $\ell_2$ normalization. The resulting re-localized features are used as queries for the next correspondence transition. This process is repeated until the temporal cycle returns to its starting frame.

\subsection{Temporal Cycle Sampling}

We consider long cycles spanning 2--6 consecutive latent frames and skip cycles with temporal offsets of 2--5 frames. At each guided denoising step, one cycle configuration is sampled uniformly from the set of considered configurations. The selected configuration is evaluated over all temporally admissible starting frames, and the resulting cycle errors are aggregated into a single objective. This strategy provides correspondence constraints across different temporal horizons without evaluating every cycle configuration at every guided step.

\subsection{Correspondence Filtering}

To reduce the influence of ambiguous matches, we compute a confidence score for each source location using its maximum cosine similarity at the first correspondence transition. Locations with confidence below the median score are excluded. We additionally require estimated coordinates at every transition to remain within the spatial interior of the pooled feature grid, excluding a one-patch boundary margin. The resulting binary mask determines which source locations contribute to the cycle-consistency loss and is treated as fixed during differentiation.

\subsection{Guidance Optimization}

TCG is applied during the first five denoising steps. At each guided step, we perform one fresh Adam optimization update with learning rate $5\times10^{-3}$. The cycle-consistency objective is differentiated with respect to the current sampling latent through the predicted-clean reconstruction and frozen diffusion model. Following optimization, we compute the realized latent correction as the difference between the optimized and original sampling latents.

We then apply partial temporal centering to the realized correction by subtracting a fraction $\beta$ of its temporal mean. Unless otherwise specified, we use $\beta=0.5$. The partially centered correction is added to the current sampling latent before continuing the original denoising schedule.

\section{Full VBench Results}
\label{sec:supp_vbench}

We provide the complete 16-dimensional VBench results
for Wan2.1-T2V-1.3B and CogVideoX-5B to complement
the selected metrics reported in the main paper.
Tables~\ref{tab:vbench_wan_expanded} and
\ref{tab:vbench_cogvideox5b} report the detailed
evaluations using five seeds per prompt, covering
temporal coherence, motion dynamics, visual quality,
and semantic consistency.

\subsection{Wan2.1-T2V-1.3B}
\label{sec:supp_vbench_wan}

Table~\ref{tab:vbench_wan_expanded} presents the detailed VBench results for Wan2.1-T2V-1.3B. TCG achieves the highest Motion Smoothness, Subject Consistency, and Background Consistency, alongside improvements in several perceptual and semantic dimensions. Although individual metrics exhibit different trade-offs, TCG obtains the highest aggregate Quality, Semantic, and Final scores, indicating favorable overall generation quality.

\begin{table}[t]
\centering
\caption{Full VBench results on Wan2.1-T2V-1.3B using Wan-expanded prompts and five seeds per prompt. Higher is better; best results are highlighted in bold.}
\label{tab:vbench_wan_expanded}
\small
\setlength{\tabcolsep}{4pt}
\begin{tabular*}{\columnwidth}{@{\extracolsep{\fill}}lccc@{}}
\toprule
\textbf{Metric} & \textbf{Wan2.1} & \textbf{FlowMo} & \textbf{TCG (Ours)} \\
\midrule
Subject Consistency    & 94.691 & 94.038 & \textbf{94.876} \\
Background Consistency & 97.845 & 97.553 & \textbf{97.925} \\
Temporal Flickering    & \textbf{99.443} & 99.384 & 99.436 \\
Motion Smoothness      & 98.442 & 98.201 & \textbf{98.512} \\
Dynamic Degree         & 70.000 & 75.556 & \textbf{76.389} \\
Aesthetic Quality      & 68.077 & 67.374 & \textbf{68.210} \\
Imaging Quality        & 68.277 & 66.797 & \textbf{68.326} \\
Object Class           & 89.130 & 88.940 & \textbf{90.380} \\
Multiple Objects       & 72.927 & \textbf{73.796} & 72.485 \\
Human Action           & 93.600 & 94.400 & \textbf{94.600} \\
Color                  & 90.404 & \textbf{90.747} & 90.566 \\
Spatial Relationship   & \textbf{75.147} & 73.478 & 74.218 \\
Scene                  & 42.645 & 42.006 & \textbf{43.096} \\
Appearance Style       & 21.344 & 21.315 & \textbf{21.448} \\
Temporal Style         & 22.864 & 22.788 & \textbf{22.952} \\
Overall Consistency    & 25.454 & \textbf{25.591} & 25.565 \\
\midrule
\textbf{Quality Score}  & 85.574 & 85.335 & \textbf{85.621} \\
\textbf{Semantic Score} & 75.610 & 75.549 & \textbf{75.889} \\
\textbf{Official Final} & 83.581 & 83.378 & \textbf{83.675} \\
\bottomrule
\end{tabular*}
\end{table}

\subsection{CogVideoX-5B}
\label{sec:supp_vbench_cogvideo}

Table~\ref{tab:vbench_cogvideox5b} presents the full
VBench results for CogVideoX-5B using CogVideoX-specific
expanded prompts. TCG achieves the highest Dynamic Degree,
Subject Consistency, and most perceptual and semantic
metrics, including Aesthetic Quality, Imaging Quality,
Object Class, and Human Action. FlowMo achieves marginally
higher Motion Smoothness and Temporal Flickering, while
TCG provides stronger motion dynamics and overall
consistency. These results further support the
effectiveness of correspondence-based guidance across
different video-generation backbones.

\begin{table}[t]
\centering
\caption{Full VBench results on CogVideoX-5B using
CogVideoX-specific expanded prompts and five seeds
per prompt. Higher is better; best results are bold.}
\label{tab:vbench_cogvideox5b}
\small
\setlength{\tabcolsep}{4pt}
\begin{tabular*}{\columnwidth}{@{\extracolsep{\fill}}lccc@{}}
\toprule
\textbf{Metric} & \textbf{Baseline} & \textbf{FlowMo}
& \textbf{TCG (Ours)} \\
\midrule
Subject Consistency    & 92.86 & 93.11 & \textbf{93.78} \\
Background Consistency & 95.40 & \textbf{95.95} & 95.65 \\
Temporal Flickering    & 98.50 & \textbf{98.94} & 98.46 \\
Motion Smoothness      & 97.77 & \textbf{97.95} & 97.94 \\
Dynamic Degree         & 81.67 & 76.11 & \textbf{82.22} \\
Aesthetic Quality      & 58.41 & 57.84 & \textbf{59.69} \\
Imaging Quality        & 55.80 & 54.58 & \textbf{56.82} \\
Object Class           & 68.24 & 64.57 & \textbf{74.13} \\
Multiple Objects       & 51.65 & 51.45 & \textbf{55.75} \\
Human Action           & 87.00 & 83.80 & \textbf{92.40} \\
Color                  & \textbf{86.16} & 85.50 & 85.20 \\
Spatial Relationship   & 49.44 & 50.25 & \textbf{52.84} \\
Scene                  & 50.33 & \textbf{50.41} & 48.75 \\
Appearance Style       & 24.06 & 24.03 & \textbf{24.17} \\
Temporal Style         & 24.95 & 24.50 & \textbf{24.98} \\
Overall Consistency    & 25.92 & 25.46 & \textbf{26.32} \\
\midrule
\textbf{Quality Score}  & 81.480 & 81.210 & \textbf{82.160} \\
\textbf{Semantic Score} & 69.750 & 68.700 & \textbf{71.680} \\
\textbf{Official Final} & 79.130 & 78.710 & \textbf{80.070} \\
\bottomrule
\end{tabular*}
\end{table}

\section{Computational Cost}
\label{sec:supp_computation}

We evaluate the inference-time computational cost of TCG against unguided generation and FlowMo on CogVideoX-5B. All methods are evaluated using 4,720 matched videos on AMD MI355X GPUs, with a resolution of $720\times480$, 81 frames, and 50 denoising steps. Table~\ref{tab:cogvideo_runtime} reports the generation time and peak allocated GPU memory for each method.

\begin{table}[t]
\centering
\caption{Inference-time computational cost on CogVideoX-5B using AMD MI355X GPUs. Runtime is measured per video.}
\label{tab:cogvideo_runtime}
\small
\resizebox{\columnwidth}{!}{%
\begin{tabular}{lcccc}
\toprule
\textbf{Method} & \textbf{Mean (s)} & \textbf{Median (s)} & \textbf{Relative} & \textbf{VRAM (GiB)} \\
\midrule
Baseline & 122.2 & 119.0 & 1.00$\times$ & 31.66 \\
FlowMo & 227.0 & 225.4 & 1.86$\times$ & 40.19 \\
TCG (Ours) & 169.1 & 164.5 & 1.38$\times$ & 40.20 \\
\bottomrule
\end{tabular}%
}
\end{table}

TCG reduces the mean generation time by 25.5\% compared with FlowMo, while requiring comparable peak GPU memory. Relative to unguided generation, TCG introduces a 1.38$\times$ runtime overhead, compared with 1.86$\times$ for FlowMo. These results indicate that restricting correspondence guidance to early denoising steps reduces inference-time computation relative to the evaluated FlowMo configuration, although both methods require additional memory for gradient-based optimization.

\section{Additional ablations}
\label{supp_sec:cycle_length}

\myparagraph{Effect of Cycle Length}
We evaluate fixed long-cycle lengths to investigate how the temporal horizon affects generation quality. As shown in Table~\ref{tab:cycle_length_ablation}, Motion Smoothness increases with cycle length, reaching its highest value at L8. Dynamic Degree peaks at L6, while Subject Consistency varies across configurations and is highest at L8. These results suggest that longer temporal cycles can improve motion smoothness, although their effects on motion dynamics and subject consistency are not monotonic.

\begin{table}[t]
\centering
\caption{Effect of fixed long-cycle length on Wan2.1-T2V-1.3B. Higher is better.}
\label{tab:cycle_length_ablation}
\small
\setlength{\tabcolsep}{8pt}
\begin{tabular}{lccc}
\toprule
\textbf{Cycle Length} & \textbf{MS} $\uparrow$ & \textbf{DD} $\uparrow$ & \textbf{SC} $\uparrow$ \\
\midrule
L2 & 98.375 & 72.306 & 94.621 \\
L4 & 98.405 & 72.917 & 94.470 \\
L6 & 98.410 & \textbf{76.389} & 94.460 \\
L8 & \textbf{98.442} & 74.917 & \textbf{94.643} \\
\bottomrule
\end{tabular}
\end{table}

\begin{table}[h]
\centering
\caption{Extended temporal centering ablation on Wan2.1-T2V-1.3B using Wan-expanded prompts. Higher is better.}
\label{tab:supp_centering_ablation}
\small
\begin{tabular}{lcc}
\toprule
\textbf{Setting} & \textbf{MS} $\uparrow$ & \textbf{DD} $\uparrow$ \\
\midrule
TCG ($\beta=0$)    & 98.509 & 72.222 \\
TCG ($\beta=0.5$)  & \textbf{98.512} & 76.389 \\
TCG ($\beta=0.75$) & 98.472 & 76.810 \\
TCG ($\beta=1$)    & 98.442 & \textbf{76.840} \\
\bottomrule
\end{tabular}
\end{table}

\myparagraph{Additional Temporal Centering Ablation} We extend the temporal centering ablation from the main paper to include $\beta=0.75$ and $\beta=1$. As shown in Table~\ref{tab:supp_centering_ablation}, $\beta=0.5$ achieves the highest Motion Smoothness, while stronger centering yields marginally higher Dynamic Degree at the expense of smoothness. These results support $\beta=0.5$ as a favorable balance between coherence and motion degree.

\section{Qualitative results}
\label{sec:supp_qualitative_results}
\begin{figure*}[!p]
 \centering
 \includegraphics[width=0.9\textwidth]{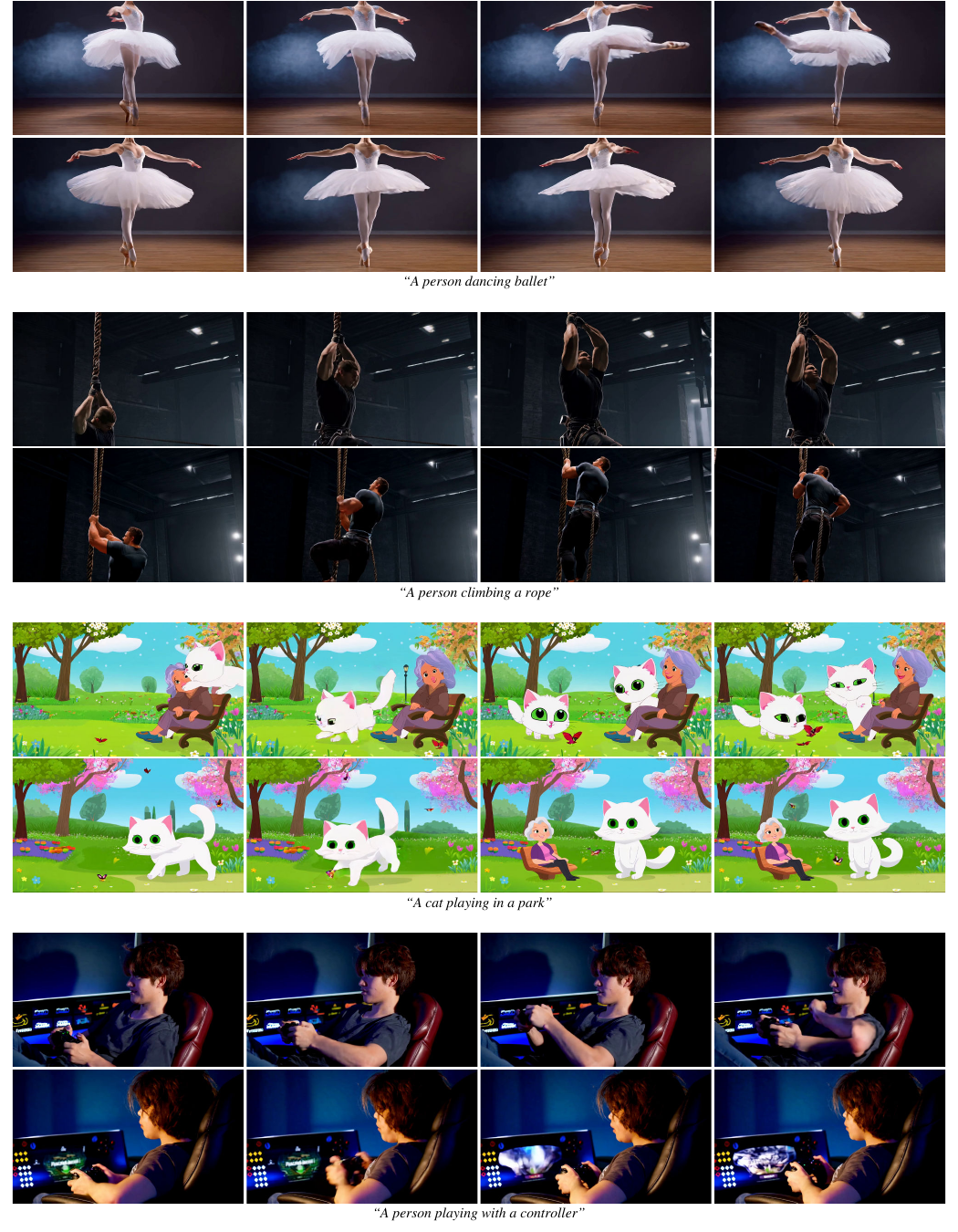}
\caption{\textbf{Qualitative comparisons across Wan2.1-T2V-1.3B backbone.} Baseline (top) and TCG-guided (bottom) results. The comparisons highlight temporal coherence, motion continuity, and prompt-specific actions. All pairs use identical prompts, seeds, and sampled timestamps.}
 \label{fig:supp_qualitative_1}
\end{figure*}

\begin{figure*}[!p]
 \centering
 \includegraphics[width=0.9\textwidth]{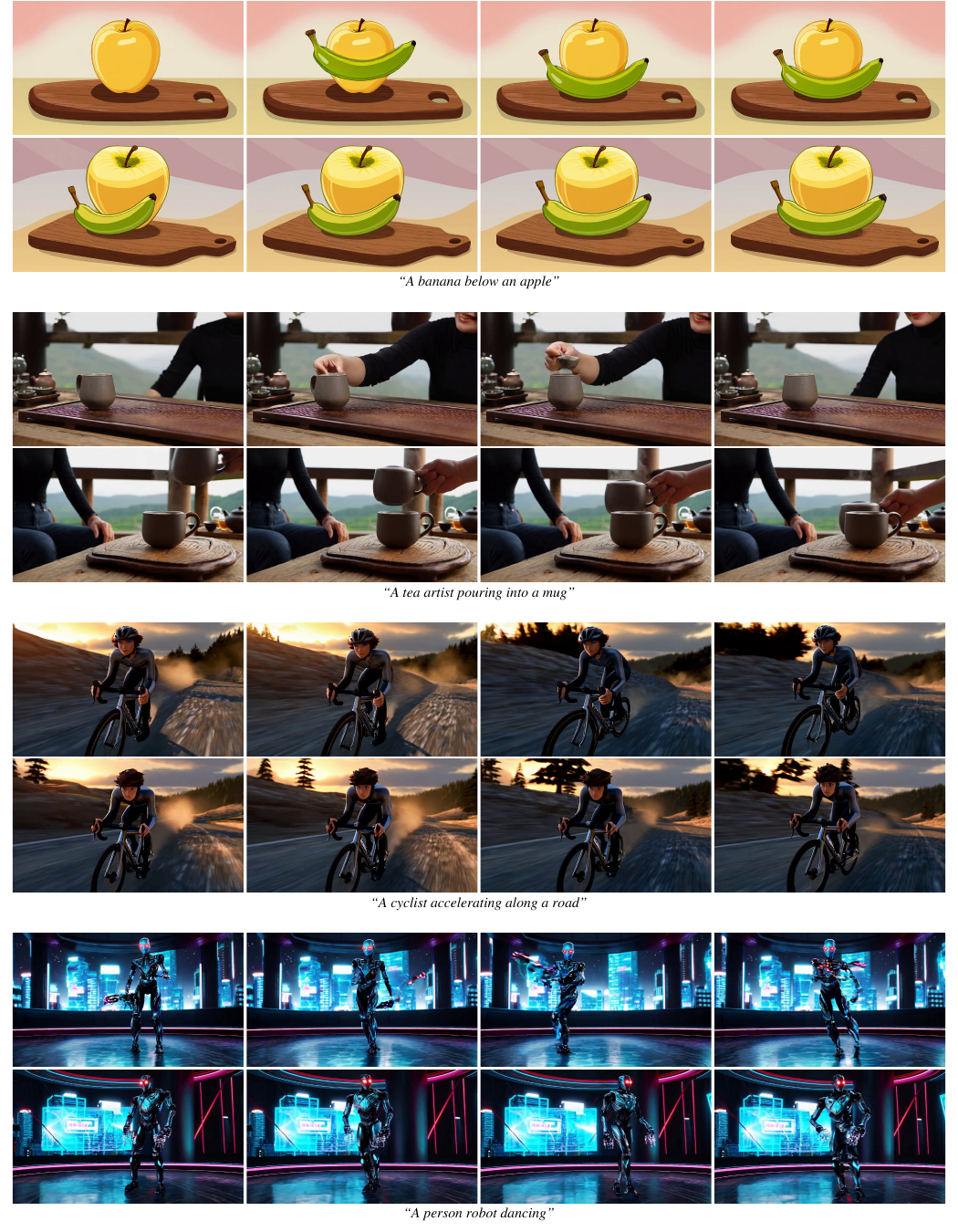}
\caption{\textbf{Qualitative comparisons across Wan2.1-T2V-1.3B backbone.} Baseline (top) and TCG-guided (bottom) results. The comparisons highlight temporal coherence, motion continuity, and prompt-specific actions. All pairs use identical prompts, seeds, and sampled timestamps.}
 \label{fig:supp_qualitative_2}
\end{figure*}

\begin{figure*}[!p]
 \centering
    \includegraphics[width=0.95\textwidth]{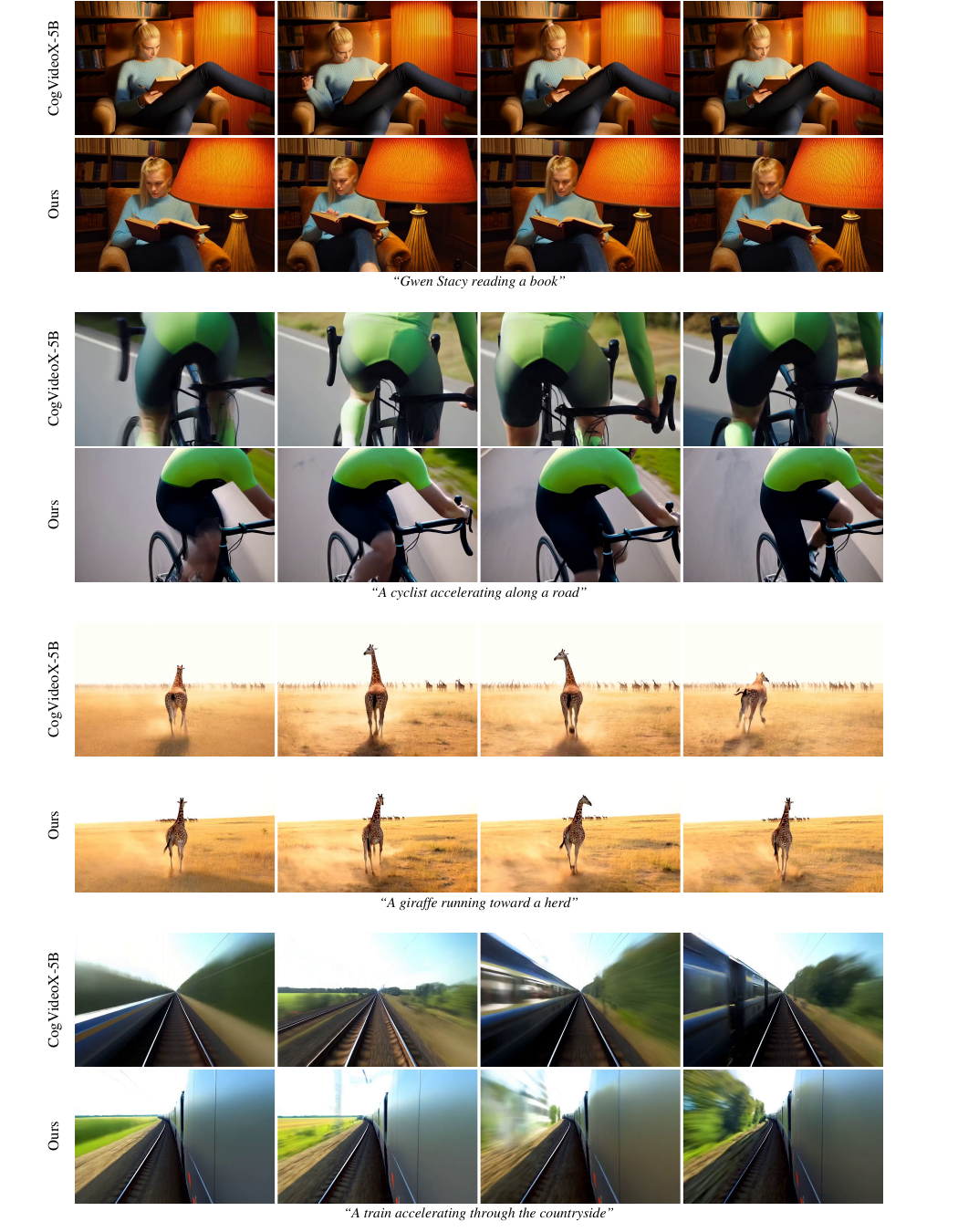}
    \caption{\textbf{Qualitative comparisons on CogVideoX-5B.}
    Baseline (top) and TCG-guided (bottom) results highlight
    temporal coherence, motion continuity, and prompt-specific
    actions. All pairs use identical prompts, seeds, and
    sampled timestamps.}
  \label{fig:supp_qualitative_3}
\end{figure*}

\begin{figure*}[!p]
 \centering
    \includegraphics[width=0.95\textwidth]{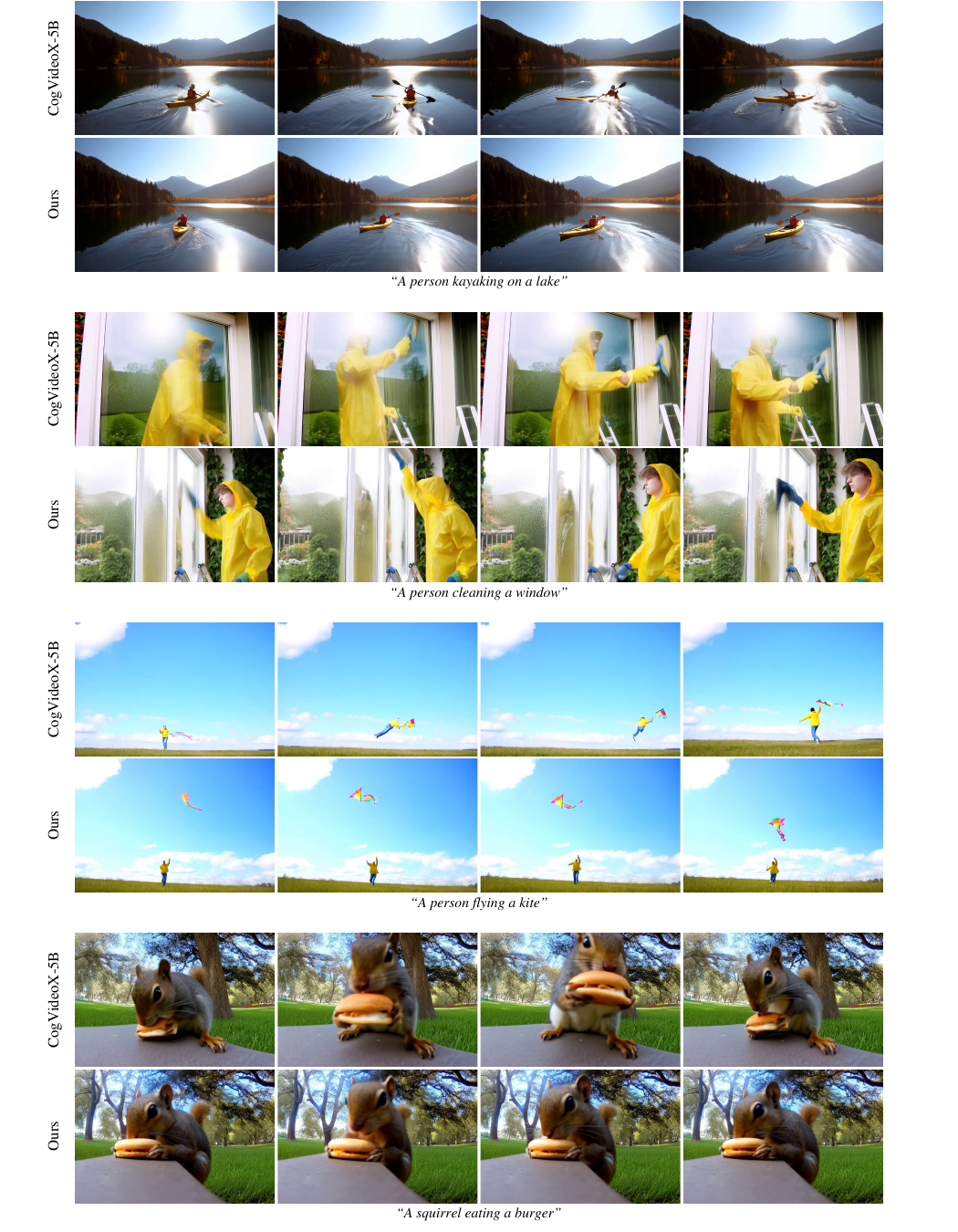}
    \caption{\textbf{Qualitative comparisons on CogVideoX-5B.}
    Baseline (top) and TCG-guided (bottom) results highlight
    temporal coherence, motion continuity, and prompt-specific
    actions. All pairs use identical prompts, seeds, and
    sampled timestamps.}
   \label{fig:supp_qualitative_4}
\end{figure*}

Additional qualitative comparisons for Wan2.1-T2V-1.3B and CogVideoX-5B are presented in
\cref{fig:supp_qualitative_1,fig:supp_qualitative_2,fig:supp_qualitative_3,fig:supp_qualitative_4}.

\end{document}